\documentclass[letterpaper]{article}
\usepackage{aaai2027}
\usepackage[hyphens]{url}

\usepackage{graphicx}
\usepackage{natbib}
\usepackage{caption}
\usepackage{amsmath}
\usepackage{subcaption}
\usepackage{amssymb}
\usepackage{amsthm}
\usepackage{booktabs}
\usepackage{tikz}

\newcommand{\mapf}{MAPF}
\newcommand{\cbs}{CBS}
\newcommand{\lazycbs}{Lazy CBS}
\newcommand{\geas}{GEAS}

\newtheorem{theorem}{Theorem}

\usetikzlibrary{arrows.meta}

\definecolor{pathblue}{HTML}{2767B2}
\definecolor{pathgreen}{HTML}{54B83F}
\definecolor{cellfill}{HTML}{FFE28A}

\tikzset{
  route/.style={
    line width=1.7pt,
    line join=round,
    line cap=round,
    -{Stealth[length=5pt,width=5pt]}
  },
  preferred/.style={
    line width=1.5pt,
    dashed,
    dash pattern=on 5pt off 3pt,
    line cap=round
  },
  start/.style={
    circle,
    inner sep=0pt,
    minimum size=7.6mm,
    text=white,
    font=\large\itshape
  },
  goal/.style={
    circle,
    inner sep=0pt,
    minimum size=7.6mm,
    fill=white,
    line width=1.7pt,
    densely dotted,
    font=\large\itshape
  },
  occupied goal/.style={
    circle,
    inner sep=0pt,
    minimum size=10.4mm,
    fill=white,
    draw=pathblue,
    line width=1.7pt,
    densely dotted
  },
  occupying agent/.style={
    circle,
    inner sep=0pt,
    minimum size=7.6mm,
    fill=pathblue,
    text=white,
    font=\large\itshape
  },
  panel title/.style={
    font=\large\bfseries,
    align=center
  }
}

\newcommand{\startnode}[4]{%
  \node[start, fill=#1] at (#2,#3) {$s_{#4}$};
}

\newcommand{\goalnode}[4]{%
  \node[goal, draw=#1, text=#1] at (#2,#3) {$g_{#4}$};
}

\title{Symmetry Reasoning for Lazy Conflict-Based Search in Multi-Agent Path Finding}
\author{Elijah	Lewis,
Andy Li,
Yue Zhang,
Graeme Gange,
Daniel Harabor,
Peter J. Stuckey}
\affiliations{
\textsuperscript{1}Monash University, Melbourne, Australia
}

\begin{document}
\maketitle

\begin{abstract}
Lazy-CBS is a well-known algorithm for optimal MAPF that replaces conventional constraint-tree search with constraint programming and nogood learning --- strategies
which can \emph{exponentially reduce} the time required to find a solution.
In this paper we consider improvements to Lazy-CBS through the addition of symmetry breaking constraints, so as to avoid repeated resolutions of conflicts that involve families of equivalent and incompatible paths.
A main challenge is that existing symmetry reasoning formulations rely on the subtree semantics of CBS; i.e., the reasoning is only valid along a given branch of a constraint-tree. By contrast, Lazy-CBS constraints must be \emph{globally valid} which requires a new approach. 
In this paper we show how to encode rectangle, target, and corridor symmetries in a constraint programming solver (GEAS) whose validity is independent of the current search branch.
We give a theoretical analysis of the new constraints and we evaluate them
empirically against a range of optimal MAPF solvers on a set of 53,000 standard problem instances. Results show that our new approach
(Lazy-CBS-RTC) solves 790 fewer instances than the strongest reported CBS variant from the literature, while solving 26,101 more problems than baseline Lazy-CBS and achieving a new state-of-the-art for optimal solving on three of the most popular and challenging MAPF domains: \texttt{empty}, \texttt{random} and \texttt{warehouse}.
\end{abstract}

\section{Introduction}

Multi-agent path finding (\mapf{}) asks for collision-free paths for agents moving on a graph from specified starts to specified goals \citep{stern2019mapf}. Conflict-Based Search (\cbs{}) is a standard optimal approach \citep{sharon2015cbs}, but its performance can deteriorate when two agents have many individually optimal path choices whose combinations repeatedly collide. In these cases, resolving one vertex or edge conflict at a time can produce an exponential number of similar high-level conflicts. Pairwise symmetry reasoning addresses this problem by replacing a local conflict split with stronger, solution-covering alternatives that eliminate whole families of colliding paths \citep{li2019rectangle,li2020new, li2021pairwise}.   

Existing CBS symmetry reasoning is formulated in terms of an explicit constraint tree (CT). A symmetry split posts different restrictions in each child of the current CT node.
The union of these restrictions eliminates all pairs of symmetric paths from the search space, thus resolving the conflict.

\lazycbs{} replaces the constraint-tree with a single lazy clause generation (LCG) model \citep{gange2019lazycbs}. It introduces conflict decisions only when needed, while low-level pathfinding propagators explain cost increases and bounded infeasibility so that the solver can learn reusable nogoods. This creates a central challenge: a CBS symmetry constraint cannot simply be copied into Lazy-CBS as a branch-local restriction.
Instead, every symmetry decision in Lazy-CBS must have a branch-independent semantic meaning. The decision may be chosen in a solver branch, but whenever it is active, its implied path restriction must remain sound under any later combination of obstacles, cost bounds, and other decisions. The low-level solver must explain failure with explanations that name the active symmetry decision. These globally meaningful explanations allow learning to accumulate around the structural reason for a conflict and to be reused throughout the shared model.

\begin{figure}[t]
  \centering
  \includegraphics[width=0.8\linewidth]{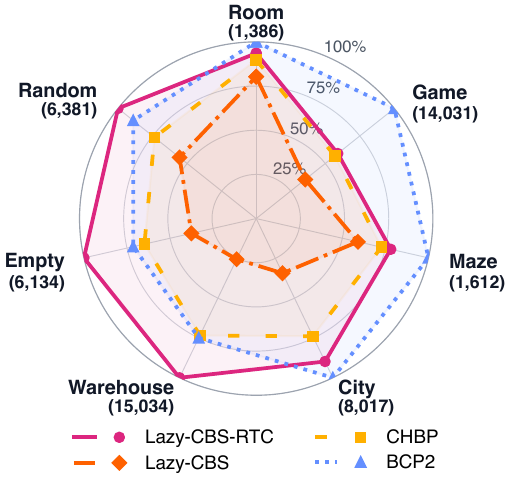}
  \caption{Solved instances by domain, normalised to the best solver in each category. Parenthesised labels show best-solved instance counts.}
  \label{fig:intro-map-family-comparison}
\end{figure}

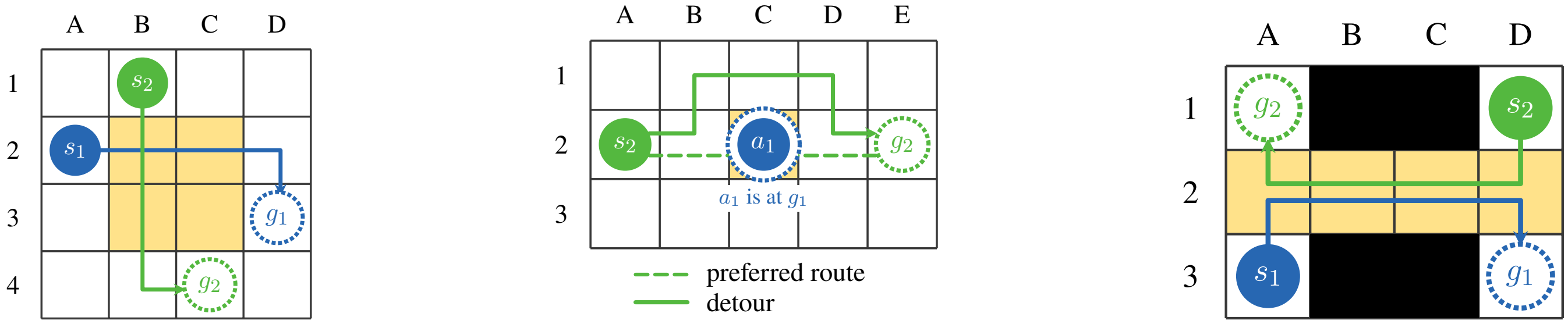
\begin{figure*}[t!]
\centering

\begin{subfigure}[t]{0.20\textwidth}
\centering
\resizebox{\linewidth}{!}{%
\begin{tikzpicture}

  \fill[cellfill] (1,1) rectangle (3,3);
  \draw[black!78, line width=0.85pt] (0,0) grid (4,4);

  \foreach \x/\letter in {0.5/A,1.5/B,2.5/C,3.5/D}
    \node[font=\large] at (\x,4.38) {\letter};
  \foreach \y/\number in {3.5/1,2.5/2,1.5/3,0.5/4}
    \node[font=\large, anchor=east] at (-0.20,\y) {\number};

  \draw[route, pathblue]
    (0.85,2.5) -- (3.55,2.5) -- (3.55,1.82);
  \draw[route, pathgreen]
    (1.5,3.15) -- (1.5,0.43) -- (2.14,0.43);

  \startnode{pathblue}{0.5}{2.5}{1}
  \startnode{pathgreen}{1.5}{3.5}{2}
  \goalnode{pathblue}{3.5}{1.5}{1}
  \goalnode{pathgreen}{2.5}{0.5}{2}

\end{tikzpicture}%
}
\caption{Rectangle conflict}
\label{fig:symm-exp-R}
\end{subfigure}
\hfill
\begin{subfigure}[t]{0.25\textwidth}
\centering
\resizebox{\linewidth}{!}{%
\begin{tikzpicture}

  \fill[cellfill] (2,2) rectangle (3,3);
  \draw[black!78, line width=0.85pt] (0,1) grid (5,4);

  \foreach \x/\letter in {0.5/A,1.5/B,2.5/C,3.5/D,4.5/E}
    \node[font=\large] at (\x,4.38) {\letter};
  \foreach \y/\number in {3.5/1,2.5/2,1.5/3}
    \node[font=\large, anchor=east] at (-0.20,\y) {\number};

  \draw[preferred, pathgreen]
    (0.85,2.34) -- (4.14,2.34);
  \draw[route, pathgreen]
    (0.85,2.66) -- (1.5,2.66) -- (1.5,3.5)
    -- (3.5,3.5) -- (3.5,2.66) -- (4.14,2.66);

  \node[start, fill=pathgreen] at (0.5,2.5) {$s_2$};
  \node[goal, draw=pathgreen, text=pathgreen] at (4.5,2.5) {$g_2$};
  \node[occupied goal] at (2.5,2.5) {};
  \node[occupying agent] at (2.5,2.5) {$a_1$};

  \node[font=\small, text=pathblue, fill=white, inner sep=1.5pt]
    at (2.5,1.72) {$a_1$ is at $g_1$};

  \draw[preferred, pathgreen] (0.65,0.62) -- (1.40,0.62);
  \node[font=\large, anchor=west] at (1.55,0.62) {preferred route};

  \draw[line width=1.7pt, pathgreen, line cap=round]
    (0.65,0.22) -- (1.40,0.22);
  \node[font=\large, anchor=west] at (1.55,0.22) {detour};

\end{tikzpicture}%
}
\caption{Target conflict}
\label{fig:symm-exp-T}
\end{subfigure}
\hfill
\begin{subfigure}[t]{0.25\textwidth}
\centering
\resizebox{\linewidth}{!}{%
\begin{tikzpicture}

  \fill[cellfill] (0,2) rectangle (4,3);
  \draw[black!78, line width=0.85pt] (0,1) grid (4,4);

  \fill[black] (1,3) rectangle (3,4);
  \fill[black] (1,1) rectangle (3,2);

  \foreach \x/\letter in {0.5/A,1.5/B,2.5/C,3.5/D}
    \node[font=\large] at (\x,4.38) {\letter};
  \foreach \y/\number in {3.5/1,2.5/2,1.5/3}
    \node[font=\large, anchor=east] at (-0.20,\y) {\number};

  \draw[route, pathgreen]
    (3.5,3.15) -- (3.5,2.60) -- (0.5,2.60) -- (0.5,3.14);

  \draw[route, pathblue]
    (0.5,1.85) -- (0.5,2.40) -- (3.5,2.40) -- (3.5,1.86);

  \startnode{pathblue}{0.5}{1.5}{1}
  \startnode{pathgreen}{3.5}{3.5}{2}
  \goalnode{pathblue}{3.5}{1.5}{1}
  \goalnode{pathgreen}{0.5}{3.5}{2}

\end{tikzpicture}%
}
\caption{Corridor conflict}
\label{fig:symm-exp-C}
\end{subfigure}

\caption{Examples of the three symmetry structures considered in this paper: (a) rectangle, (b) target, and (c) corridor conflicts. Blue and green denote
agents $a_1$ and $a_2$, respectively. Filled circles indicate
agent positions, dotted circles indicate goal vertices, coloured
lines show example paths, yellow cells highlight the relevant
symmetry region, and black cells denote obstacles.}
\label{fig:symmetry-examples}
\end{figure*}

In this paper we show how to compile the solution-covering splits of CBS symmetry reasoning into globally valid guarded constraints. 
Thus rectangle conflicts become barrier atoms, target conflicts use a cost predicate to guard a persistent obstacle, and corridor conflicts become ordering constraints with threshold variables. The low-level pathfinder propagates and explains these constraints in terms of their semantic objects, preserving their validity independent of the current solver branch.
We then tackle these models using the \geas{} LCG engine \citep{gange2020core}.

Across 53,000 standard MAPF benchmarks our new Lazy-CBS-RTC algorithm optimally solves 45,588 instances:
790 fewer than the strongest reported CBS variant and 26,101 more than vanilla Lazy-CBS.
We also report 
best-in-class results on three popular domains (\texttt{empty}, \texttt{random} and \texttt{warehouse}) and a new milestone for optimal MAPF solving: 710 agents (+160 vs BCP2~\cite{bcp2}, a recent MIP-based solver, and +50 more than CBS).
Figure~\ref{fig:intro-map-family-comparison} gives a summary, showing success rates per domain for each baseline vs. virtual best. 

The rest of the paper is structured as follows: (i) we give a necessary background; (ii) we present our three global encodings; (iii) empirical evaluation; (iv) concluding remarks. 

\section{Preliminaries}
\subsection{Problem Setup}
A \emph{Multi-Agent Path Finding} (MAPF)~\cite{stern2019mapf} instance is given by an undirected graph $G=(V,E)$ and a set of $k$ agents $A=\{a_1,\ldots,a_k\}$.
Each agent $a_i$ has a start vertex $s_i \in V$ and a goal vertex $g_i \in V$.
A valid instance requires that no two agents share a start vertex or a goal vertex.
In this paper, we primarily consider grid maps, which can be represented as undirected, connected, unit-cost graphs.

A path for agent $a_i$ is a sequence $\pi_i = \langle \pi_i(0), \pi_i(1), \ldots \rangle$ such that $\pi_i(0)=s_i$ and, for every timestep $t$, either $\pi_i(t+1)=\pi_i(t)$ or $(\pi_i(t),\pi_i(t+1))\in E$, that is, at each timestep, an agent may either wait at its current vertex or move to an adjacent vertex.
The cost $c_i$ of $a_i$ is the earliest timestep such that $\pi_i(c_i)=g_i$ and the agent remains at $g_i$ afterwards.
A solution $\Pi$ is a set of paths, one for each agent, $\Pi=\langle \pi_1,\pi_2,\ldots,\pi_k\rangle$.
A solution is feasible if it contains no vertex or edge conflicts. A vertex conflict occurs when two agents occupy the same vertex at the same timestep, i.e., $\pi_i(t)=\pi_j(t)$ for some $i \neq j$.
An edge conflict occurs when two agents traverse the same edge in opposite directions at the same timestep, i.e.,
$\pi_i(t)=\pi_j(t+1)$ and $\pi_j(t)=\pi_i(t+1)$.
In this paper, we consider optimal MAPF under the sum-of-costs objective, which minimises $\sum_i^k c_i$. 

\subsection{Conflict-Based Search}
\emph{Conflict-Based Search} (CBS)~\cite{sharon2015cbs} is a two-level algorithm for optimal MAPF. Its high-level search explores a constraint tree. Each node $N$ contains a set of constraints $C_N$ and paths $\Pi_N$, where each $\pi_i$ is a shortest path satisfying the constraints in $C_N$ that apply to agent $a_i$. The node cost is the sum of the path costs. CBS expands nodes in best-first order and returns the first node whose paths are conflict-free.

Otherwise, CBS selects a conflict between agents $a_i$ and $a_j$ and creates child nodes with alternative constraints that forbid one agent or the other from participating in that conflict. After adding a child constraint, the low-level search replans the affected agent, while the other paths are inherited from the parent.
Such search process continues until no conflict exists in the next expanded node.

\subsection{Pairwise Symmetry Reasoning}
A standard vertex or edge split removes only one observed conflict, even when agents have many equivalent path choices whose combinations produce further collisions. \emph{Pairwise symmetry reasoning} in CBS (CBS-RTC)~\cite{li2021pairwise} detects these path families and replaces a standard split with specialised, solution-covering alternatives that eliminate many colliding path combinations at once. Figure~\ref{fig:symmetry-examples} illustrates the taxonomy we follow of Li et al.~\cite{li2021pairwise}, which considers:
\textbf{rectangle symmetry}, where two agents cross a rectangular region from different sides; \textbf{target symmetry}, where one agent is parked at its goal while another attempts to enter that goal; and \textbf{corridor symmetry}, where two agents traverse a narrow corridor in opposite directions.

\subsection{Lazy CBS}
Another problem with CBS is that each constraint is only applied to a local branch (a child at generation, and its descendants.)
In contrast, the constraints proposed 
by \emph{Lazy CBS}~\cite{gange2019lazycbs} are globally true.
It replaces the explicit high-level constraint tree of CBS with a lazily constructed constraint programming model solved using lazy clause generation (LCG). Each agent $a_i$ has a cost variable $c_i$ and a pathfinding propagator. The propagator finds a shortest path for $a_i$ under the currently active conflict decisions and raises the lower bound of $c_i$ when those decisions require a longer path.

When a candidate plan contains a conflict, Lazy CBS does not generate explicit child nodes. Instead, it extends the shared constraint model with a decision variable representing the
possible resolutions of the conflict. For a vertex conflict at location $v$ and timestep $t$, it introduces a variable $p[v,t]$, where $p[v,t]=i$ indicates that agent $a_i$ is permitted to occupy $v$ at time $t$. For any agent $a_i$, the assignment $p[v,t]\neq i$ acts as a vertex-time obstacle $(a_i,v,t)$. The LCG solver searches over assignments to these variables, thereby representing the high-level conflict-resolution space implicitly. Each pathfinding propagator retains its current path and replans only when an active assignment invalidates that path. The pathfinding propagators explain inferred path-cost lower bounds in terms of the active conflict decisions. LCG records these explanations as nogoods, allowing information learned in one part of the search to be reused elsewhere. 

The conflict variables and learned nogoods remain in the shared constraint model across solver branches. The original Lazy-CBS formulation introduces only vertex- and edge-time restrictions. Pairwise symmetries can therefore still lead to repeated conflict discovery, while existing symmetry-breaking constraints cannot be transferred unchanged because they are formulated as CT-local restrictions.

\subsection{Branch-and-Cut-and-Price for MAPF}
\emph{Branch-and-Cut-and-Price for Multi-Agent Path Finding} (BCP-MAPF) is an optimal MAPF solver based on branch-and-cut-and-price, a mathematical optimisation framework~\cite{bcp,bcp2}. 
At each node of a branch-and-bound tree, a master problem selects one path for each agent from a dynamically generated set of candidate paths. Conflict constraints exclude incompatible path combinations, while low-level pricing problems generate new paths that can improve the current relaxation. 
Branching is used when the resulting solution remains fractional. \emph{BCP2-MAPF}~\cite{bcp2} improves upon the earlier BCP-MAPF implementation through a low-level pathfinder that searches over time intervals.
Note that BCP2 also handles rectangle, target and corridor symmetries by linear cut generation, quite distinct to the approach for CBS or Lazy-CBS.
We include BCP2-MAPF as a representative state-of-the-art baseline in our experimental evaluation.

\section{Rectangle Symmetry}
\label{sec:rectangle}

A rectangle symmetry arises when two agents must cross a rectangular area in incompatible directions \citep{li2019rectangle,li2021pairwise}.
Fig~\ref{fig:symm-exp-R} shows an example in which agent $a_1$ is trying to cross the rectangle region horizontally, and $a_2$ is trying to cross the region vertically.
Resolving one vertex conflict at a time may repeatedly expose another collision between equivalent paths through the same rectangular area. Rectangle reasoning in CBS instead introduces barrier constraints that eliminate entire families of incompatible crossings.
\subsection{Encoding}
When a conflict is detected, the solver tests vertex conflicts whose two agents approach the conflicted cell from different axes. It labels the agent traversing the rectangle horizontally as $a_H$ and the agent traversing it vertically as $a_V$. It then traces their current paths to recover the rectangle corners and the synchronised entry time. This is defined as the intersection of the rectangles defined by the earliest and latest point on the agents path that are Manhattan optimal from the collision point (see~\cite{li2019rectangle}).
Interestingly, since we add a globally valid constraint, we do not need to consider different classes of rectangle symmetries 
as in CBS.

CBSH-RTC resolves rectangle symmetry with barrier constraints.
A barrier is a set of vertex constraints laid along an exit border of the rectangle: each of the two agents is forbidden from occupying any cell of its own exit border at the timestep it would otherwise reach that cell.
Unfortunately, this reasoning does not carry over to Lazy-CBS.
A barrier constraint is sound only with respect to the constraint set that gave rise to the rectangle conflict; it is only guaranteed to be valid inside one branch of the search. 
Lazy-CBS, by contrast, learns constraints and reuses them everywhere it searches, so every constraint it derives must be globally sound: under any set of assumptions, the constraint must not eliminate a feasible solution. In this section we develop a new formulation of rectangle symmetry, which we call global rectangle constraints, whose constraints are sound everywhere.
For a detected rectangle, the solver constructs the four standard barrier constraints described by \citet{li2019rectangle}. The constraints are indexed by the affected agent and by whether the blocked frontier is encountered at entry or at exit:
\begin{itemize}
  \item $C_{1}$ and $C_{2}$, which block $a_H$ at the entry-side and exit-side frontiers, respectively;
  \item $C_{3}$ and $C_{4}$, which block $a_V$ at the entry-side and exit-side frontiers, respectively.
\end{itemize}
Each constraint is a sequence of vertex--time restrictions along one rectangle frontier. Although $a_H$ and $a_V$ describe the agents' directions of travel, each frontier itself is perpendicular to that direction. In standard CBS, selecting one constraint creates a child node whose local constraint set contains its obstacle sequence. In Lazy-CBS, each retained constraint $C_k$ has a Boolean activation atom $B_k$: $B_k$ is true exactly when $C_k$ is active for the affected agent's low-level pathfinder. The rectangle split is posted as the disjunction
\[
  B_1 \lor B_2 \lor B_3 \lor B_4.
\]
The clause enforces that at least one barrier constraint is satisfied removing incompatible paths that cross the rectangle area.
Because the clause remains in the shared model for the remainder of search, the same rectangle conflict cannot recur.

\subsection{Low-Level Propagation and Explanation}

From the low-level pathfinder's point of view, an active rectangle barrier is just a compact source of ordinary time-indexed obstacles, $(v,t)$.
When a barrier variable $B$ is true, the propagator expands it into the sequence of forbidden states $(v_0,t_0), (v_1,t_1), \ldots, (v_k,t_k)$ for the affected agent. During search, any successor that would occupy one of these states is rejected in the same way as a vertex mutex.

The explanation, however, is not written in terms of the expanded vertex-time obstacles. If bounded search cannot find a path due to the active rectangle barrier, the propagator reports the barrier variable $B$ as the cause for the whole blocked frontier. This is the main advantage of representing the rectangle as a global variable rather than as many independent mutexes. A learned clause can say that the current cost bound and the active rectangle barrier cannot coexist with the other active blockers, instead of learning a weaker clause about one particular cell of the rectangle. If the same barrier is rediscovered later, the same variable can appear again in explanations, so learning accumulates around the geometric reason for failure rather than around incidental vertex conflicts.

\subsection{Correctness}

\begin{theorem}[Rectangle split]\label{thm:rectangle-soundness}
For every rectangle accepted by the standard detector, posting the corresponding barrier clause preserves every collision-free solution satisfying the previously posted constraints.
\end{theorem}
\noindent\emph{Proof sketch.}
The barrier disjunction removes pairs of agent 
paths which simultaneously violate all barrier constraints. 
But any pair of paths that violate all barrier constraints must inevitably conflict in the rectangle area (see~\cite{li2019rectangle}, hence they remove no collision free solution.

\section{Target Symmetry}
\label{sec:target}

Target symmetry occurs when one agent has reached its goal and waits there while another agent wants to enter the same vertex \citep{li2021pairwise}. In standard \cbs{}, this can be handled as a vertex conflict at the target location and timestep. That local split is often too weak. If the target agent is already parked, forbidding only one timestep for the moving agent may simply delay the same conflict. Conversely, forbidding only the target agent at that timestep may fail to capture that the target agent must leave or arrive later.

\subsection{Encoding}

\newcommand{\pjslt}{\leq}
\newcommand{\pjsge}{>}

Let $a_g$ be the target agent, $g$ its goal, $a_m$ the moving agent, and $t$ the conflict time. A target conflict is detected at $g$ when $a_g$ is already waiting at time $t$.

Lazy CBS represents the split directly with the GEAS cost predicate $cost(a_g) \pjslt{} t$. This predicate is true exactly when the current assignment commits $a_g$ to reaching its goal by the conflict time, so that $a_g$ is parked at $g$ from time $t$ onward. The opposite branch is $cost(a_g) \pjsge t$, meaning that the solver does not allow $a_g$
to be at $g$ at the conflict time.

When target symmetry is enabled, the solver registers $cost(a_g) \pjslt t$ with the moving agent's low-level pathfinding propagator as the guard for a persistent target barrier:
\[
  cost(a_g) \pjslt t
  \Rightarrow
  \forall t' \in [t,H],\ a_m(t') \ne g ,
\]
where $H$ is the finite planning horizon induced by the current cost upper bound. Operationally, whenever GEAS makes $cost(a_g) \pjslt t$ true, the low-level search for $a_m$ treats $g$ as blocked at every timestep from $t$ onward. Whenever GEAS makes $cost(a_g) \pjsge t$ true, the persistent barrier is inactive because the parked-target assumption has been rejected.

Thus, the target split is encoded as a globally valid guarded constraint by reusing an existing cost predicate as the guard for a persistent obstacle. No separate target-conflict selector is needed. In a conventional CBS tree, the two sides of a target conflict would instead live in different child nodes. One child constrains the moving agent, while the other forces the target agent to avoid being parked at the relevant time. Those constraints are branch-local assumptions.

\subsection{Low-Level Propagation and Explanation}

Target barriers matter most when a non-target agent's bounded search fails. An active target barrier is persistent: it rejects every state $(g,t')$ with $t' \geq t$ for every agent other than $a_g$. If no bounded path exists, the propagator returns a conflict containing the active blockers and the current cost upper-bound literal. This tells \geas{} that the current set of choices cannot all remain true unless a cost bound is raised or one of the active guarded restrictions is relaxed.

The explanation uses the parked-target atom rather than an infinite list of vertex obstacles. If the failed search encounters a target barrier, the emitted literal is the selector that activated the barrier, $cost(a_g) \pjslt t$. Equivalently, the learned clause can require $\text{cost}(a_g) \pjsge t$, unless another active blocker or the cost bound changes. This keeps the reason aligned with the semantic choice that created the barrier.

\subsection{Correctness}

\begin{theorem}[Target guard]\label{thm:target-soundness}
The guarded target barrier
\[
  cost(a_g) \pjslt t \Rightarrow \forall t' \geq t,\ a_m(t') \ne g
\]
preserves every collision-free solution satisfying the previously posted constraints.
\end{theorem}
\noindent\emph{Proof sketch.}
If $cost(a_g) \pjsge t$, the guard is false. Otherwise $a_g$ has reached $g$ by time $t$ and, by the MAPF goal-waiting convention, occupies $g$ at every $t' \geq t$. Collision-freedom then implies that $a_m$ cannot occupy $g$ at any such time, so the consequent holds. Thus the guard exactly captures the two valid ways to resolve the target conflict. The supplementary material contains the full proof.

\section{Corridor Symmetry}
\label{sec:corridor}

Corridor symmetry appears when two agents must pass through a narrow passage in opposite directions \citep{li2021pairwise}. A one-cell-wide corridor cannot safely contain both agents moving toward each other unless one agent waits outside while the other clears the passage. A sequence of ordinary vertex and edge mutexes can eventually enforce this ordering, but it does so indirectly and after many such conflicts. Corridor reasoning introduces the ordering explicitly.

\subsection{Detection}
When a vertex or edge conflict is found, the detector attempts to find a corridor including the conflict location or edge. A corridor is detected as a connected subgraph of degree-2 nodes and is represented as an ordered list of cells whose endpoints are the corridor exits. For each participating agent, the solver scans the current path to determine whether the path crosses the corridor from one endpoint to the other. 

The detector determines there is a corridor conflict only if both agents cross the corridor and their directions are opposite. The resulting conflict stores the two directed traversals, the corridor length $L$, and the original conflict location or edge.

\subsection{Ordering Split}

\newcommand{\exit}{\operatorname{ex}}

A corridor conflict is encoded by choosing which agent exits the corridor first. Let $c_i$ and $c_j$ be the directed corridor traversals for agents $a_i$ and $a_j$ in opposite directions. For a traversal $c$, let
{}
\(
  \exit(a,c)
\)
be the time at which it moves from the last corridor cell to the outside exit vertex,
after having entered the corridor from the opposite end.

The solver creates a Boolean selector variable $cs$ deciding whether $a_i$ exits first or $a_j$ exits first, together with two global integer threshold variables $T_i$ and $T_j$. The variable $T_i$ is used in the branch where $a_i$ exits first, and $T_j$ is used in the symmetric branch where $a_j$ exits first.
The global constraint posted is
\[ 
\begin{array}{rcl}
&& \exists \exit(a_i,c_i) \wedge \exists \exit(a_j,c_j)  \rightarrow \\
(cs  & \rightarrow & \exit(a_i,c_i) \leq T_i \wedge \exit(a_j,c_j) \geq T_i + L + 1)  \\
\wedge (\neg cs & \rightarrow & \exit(a_j,c_j) \leq T_j \wedge \exit(a_i,c_i) \geq T_j + L + 1) \\
\end{array}
\]
If $cs$ holds then agent $a_i$ gets to use the corridor first; the first conjunct requires $a_i$ to have cleared the corridor by the chosen threshold $T_i$, and the second constraint prevents $a_j$ from exiting the corridor before the earliest time it could (it can enter at $T_i + 1$ and then traverse the $L$ cells of the corridor). 
If $\neg cs$ holds then agent $a_j$ uses the corridor first symmetrically.

The threshold lower bound is computed as the earliest obstacle-free exit time for the corresponding directed traversal. The upper bound is the current solution upper bound. The threshold variables are GEAS variables, so the branch chooses an ordering and threshold value, while the guarded implications defining the corridor ordering remain part of the global model.  Note that importantly if an agent $a_i$ does not exit the corridor after entering from the other end (it may not use the corridor at all, or it may enter by the same side it enters) then $\exit(a_i,c_i)$ does not exist and the constraint trivially holds. 

\subsection{Low-Level Corridor Search}

Corridor constraints are more complex because a violation is not determined by a single vertex-time state. The pathfinder must know whether the agent has exited the directed corridor, having entered through the opposite endpoint, and how the exit time compares with the active threshold. When active corridor constraints exist, the low-level search therefore augments each state from $(v,t)$ to $(v,t,\sigma)$, where $\sigma$ records the corridor-traversal status needed by the active guarded constraints.

For the first agent in an ordering branch, the active constraint is an exit-time upper bound. The pathfinder tracks whether the path has entered the directed corridor and checks the threshold when the path moves from the final interior cell to the outside exit vertex. If the exit time is greater than the threshold, the completed traversal is rejected. For the delayed agent, when the path moves from the final interior cell to the outside exit, the pathfinder checks whether the exit time is earlier than the required threshold. If so, the state is marked as invalid, and the path is rejected.

If a path backs out through the same endpoint it entered, the corridor state is cleared. This distinction is important because merely touching a corridor entrance is not a violation. The ordering constraint rules out completing the directed traversal at the wrong time, while still allowing paths that enter and retreat, wait near an endpoint, or avoid the corridor entirely.

\subsection{Low-Level Explanations}

Corridor explanations differ from other explanations because a corridor constraint is not a fixed list of forbidden $(v,t)$ states. A path violates a corridor constraint only when it completes the relevant directed traversal at a time ruled out by the active ordering branch. The propagator therefore explains a failed bounded search using the guarded corridor constraint, rather than by emitting the individual corridor cells as vertex mutexes.

Consider the branch 
where $a_i$ exits first ($cs$ holds). 
For $a_j$, the relevant reason is not that a particular corridor cell was blocked. The reason is $cs$, i.e. that the selector chose the $a_i$-first branch and the current bound on $T_i$ requires $a_j$ to exit the directed corridor no earlier than $T_i+L+1$. If every bounded path for $a_j$ either violates this delayed-entry condition or is blocked by other active constraints, the explanation contains the ordering selector $cs$, the relevant bound on $T_i$, the cost-bound literal for $a_j$, and the other active blockers needed for the failed search.

The learned clause can then repair the failure in one of the semantically meaningful ways. GEAS may choose the opposite ordering, move the threshold, raise the cost bound for the affected agent, or relax another active restriction. It does not learn an accidental vertex conflict inside the corridor. The selector and threshold should appear in the explanation only when the failed search depends on excluding paths that complete the directed corridor traversal at a forbidden time.

\subsection{Global Ordering Constraints}

The corridor split also illustrates a second difference between CBS and Lazy CBS. In a CBS tree, the $a_i$-first and $a_j$-first cases are separated into child nodes, and each child is interpreted relative to the constraints already present at that node. Corridor reasoning in CBS must account for whether an agent has an alternate path to its goal that avoids the corridor and is faster than waiting to traverse it.

Lazy CBS cannot encode this as a globally valid constraint that an alternate path exists or does not exist. Other global decisions may later add constraints that change which bypasses are available. Instead, Lazy CBS posts only the globally valid ordering implication.

\subsection{Correctness}

\begin{theorem}[Corridor ordering]\label{thm:corridor-soundness}
For an accepted one-cell-wide corridor conflict, the global constraint posted preserves any collision-free solution provided that each agent traverses the corridor at most once in each direction. 
\end{theorem}
\noindent\emph{Proof sketch.}
If both agents complete the detected opposite directed traversals, they cannot pass inside a one-cell-wide corridor.  
One traversal therefore clears the corridor first.  
Selecting that agent's exit time as the threshold $T_i$ satisfies its exit constraint and forces the other agent's exit time to be no earlier than $T_i + L + 1$.
There is no possible non-conflicting path for the other agent, since it must enter the corridor at earliest $T_i+1$ and then traverse the length $L$ to reach the other end.
 The symmetric branch covers the other order.  A path that waits, retreats, or takes a bypass does not complete the guarded traversal and is not excluded. The supplementary material proves the ordering claim and the global validity of its guarded encoding.
 
 However, this formulation may eliminate some feasible solutions in the case where the optimal solution involves an agent crossing the same corridor in the same direction multiple times with another agent crossing inbetween.
 Although such coner case can be constructed, we did not observe any in practice: none of the 39,383 co-solved benchmark instances produced a suboptimal solution.
 A more complex formulation is provided in the supplementary material, which is complete but unnecessary for any meaningful instances.

\section{Implementation Notes}
Our implementation extends the existing C++ Lazy-CBS solver~\cite{gange2019lazycbs}, which is built on lazy clause generation
.  We add
the rectangle, target, and corridor conflict handlers described above while retaining
the solver's incremental low-level pathfinding and shared nogood-learning
architecture.

The propagator reports the activating literal of a symmetry object in a low-level failure explanation, rather than the individual states it excludes. 
We use the minimal-explanation procedure from Lazy-CBS: a backward pass identifies blockers relevant to reaching the goal within the current bound, and a forward pass retains only blockers encountered by the corresponding reachable frontier. 
This is particularly important for persistent target barriers and corridor orderings, whose coarse expansion may place many irrelevant restrictions in a learned nogood. 
The resulting explanation is handed unchanged to the LCG solver, which can revise the relevant selector, cost predicate, threshold, or path-cost bound.
When the map size grows to larger than $256\times256$ the implementation uses a sparse representation of the map.

\section{Experimental Results}
We evaluate on the standard 33-map MAPF benchmark set  \citep{stern2019mapf} using \texttt{even} and \texttt{random} scenarios. For each scenario we increase the number of agents in increments of
five and allow 180 seconds per run. Scenario evaluation terminates after two consecutive timeouts. 
The largest solved instance contains 710 agents. Detailed per-map
frontiers are reported in the supplementary material.
All experiments were conducted on AMD EPYC Milan servers with 64 CPU cores and 128~GB of RAM. We compare our approach against 
original Lazy-CBS and two leading frontier solvers: CBSH2-RTC-CHBP (CHBP) \citep{shen2023beyond} and BCP2-MAPF (BCP2). 

\begin{figure*}[t]
  \centering
  \includegraphics[width=\textwidth]{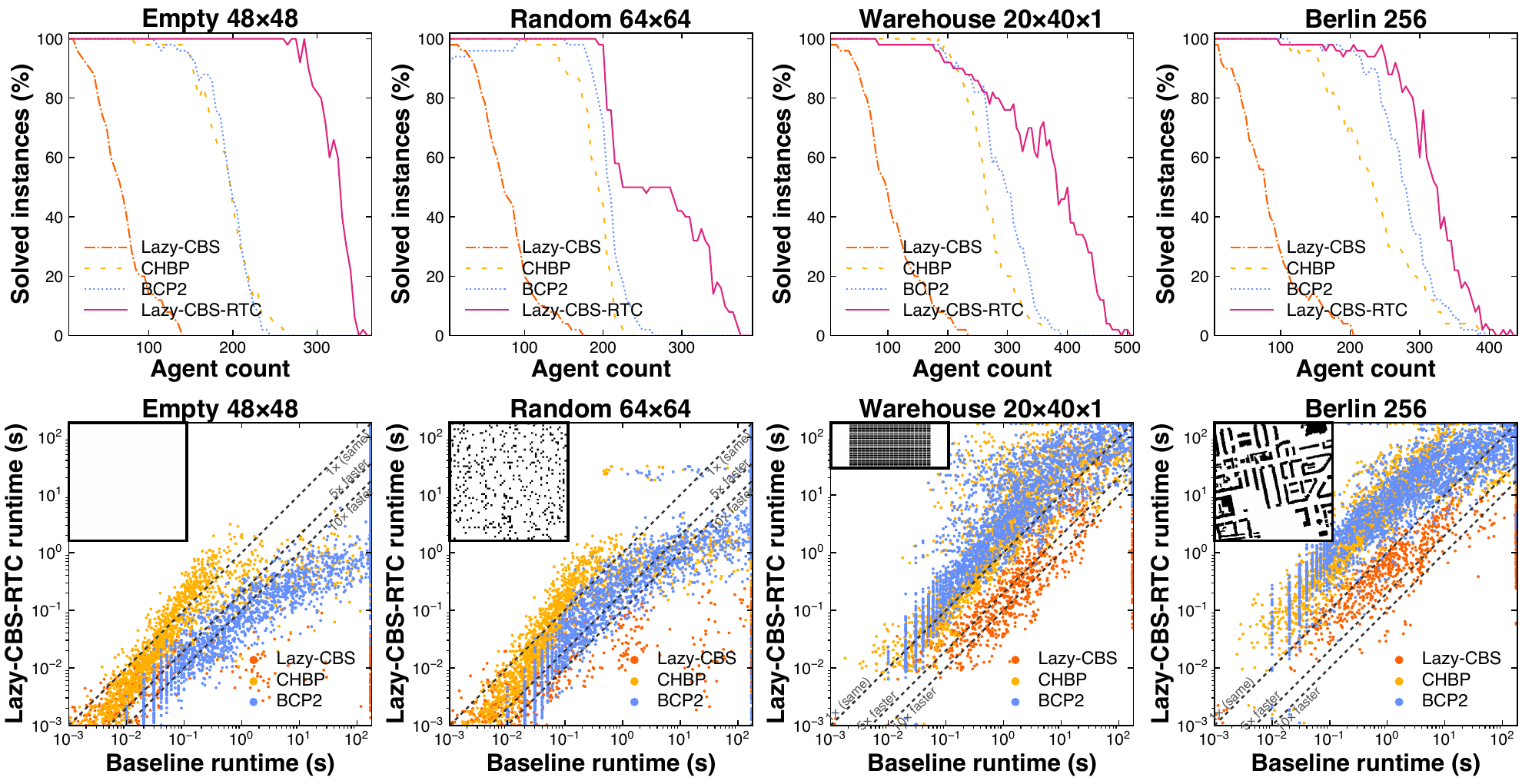}
  \caption{Solve-rate and runtime comparison on four representative maps. Top: solved percentage by agent count; higher curves are better, and curves extending farther right retain solutions at larger agent counts. Bottom: paired runtime comparisons of Lazy-CBS-RTC (vertical axis) against each baseline (horizontal axis) on instances solved by both; points below the diagonal favour Lazy-CBS-RTC, and dashed lines indicate runtime ratios.}
  \label{fig:four-map-runtime-comparison}
\end{figure*}

\subsection{Symmetry Reasoning}

Table~\ref{tab:incremental-symmetry-results} reports the solved-instance count after the addition of each symmetry reasoning method;
in order: Plain $\rightarrow$ R $\rightarrow$ RT $\rightarrow$ RTC.
Parentheses show relative increase to the configuration immediately to
its left. 
We compare variants of Lazy-CBS with CBSH2,
which allows us to measure the effect of the different formulations in each framework (globally valid vs. branch-local).

Rectangle reasoning produces the largest single increase, 
more than doubling the Lazy CBS success rate.
The addition of Target and Corridor reasoning adds a further 3,263 and 2,577 instances respectively.
Overall, RTC solves 26,101 more instances (+133.9\%). The same increasing trends are observed for CBSH2
though its gains are smaller in absolute
terms. The pattern confirms all three symmetry types contribute beyond the preceding configuration. 

\begin{table}[t]
  \centering
  \small
  \setlength{\tabcolsep}{2pt}
  \begin{tabular}{@{}lcccc@{}}
    \toprule
    Solver & Plain & R & RT & RTC \\
    \midrule
    CBSH2
      & 23,587
      & 28,271 {\scriptsize(+4,684)}
      & 31,388 {\scriptsize(+3,117)}
      & 32,942 {\scriptsize(+1,554)} \\
    Lazy-CBS
      & 19,487
      & 39,748 {\scriptsize(+20,261)}
      & 43,011 {\scriptsize(+3,263)}
      & 45,588 {\scriptsize(+2,577)} \\
    \bottomrule
  \end{tabular}
  \caption{Cumulative solved instances as rectangle (R), target (T), and
  corridor (C) reasoning are added. Parentheses show the increase over
  the preceding configuration.}
  \label{tab:incremental-symmetry-results}
\end{table}

 \subsection{Full RTC Configuration}

The strongest final configuration is Lazy-CBS-RTC. It combines rectangle
barriers, target barriers, and corridor ordering constraints with the final
explanation granularity. Table~\ref{tab:every-fifth-agent-comparison} compares
it with BCP2-MAPF, CBSH2-RTC-CHBP, and plain
Lazy-CBS on the common benchmark set.

Lazy-CBS-RTC is second overall, solving 45,588 instances---790 fewer than
BCP2---while solving 6,205 instances that none of the other compared solvers
solve. It is also strongest on incomplete runs: it obtains the best lower bound
on 2,152 unsolved instances, compared with 505 for BCP2 and 102 for plain
Lazy-CBS. Finally, it solves the largest individual instance (710 agents),
exceeding the 660-agent maximum of CBSH2-RTC-CHBP. These results show that the
final configuration is competitive not only in solved count but also in the
quality of progress on the remaining hard instances.
Table~\ref{tab:radar-map-family-solved} breaks these totals down by map family.
Lazy-CBS-RTC is best on Empty, Random, and Warehouse, where it solves 1,754,
699, and 3,764 more instances than BCP2, respectively. BCP2 remains strongest on City, Game,
Maze, and Room, so the aggregate comparison reflects complementary strengths
rather than uniform dominance across all map structures.

Figure~\ref{fig:four-map-runtime-comparison} complements the aggregate counts
with solve-rate and runtime behaviour on four representative maps. In the upper row, each
curve reports solved percentage as agent count increases; higher curves and curves
that extend farther right indicate stronger scalability. Lazy-CBS-RTC extends the
solved frontier on all four maps, particularly on the Warehouse and Berlin instances. The lower
row compares the runtime of Lazy-CBS-RTC directly with each baseline on
instances solved by both methods. Points below the diagonal indicate that
Lazy-CBS-RTC is faster, and the dashed lines show multiplicative runtime
ratios. These paired comparisons show that the extra solved instances do not
come solely from trading away performance on shared, easier instances.

\begin{table}[htbp]
  \centering
  \small
  \begin{tabular}{lrrrr}
    \toprule
    Method & Total & Unique & Best LB & Max agents \\
    \midrule
    BCP2 & \bf 46,378 & \bf 6,912 & 505 & 550 \\
    CBSH2 & 36,049 & 121 & 98 & 660 \\
    LCBS & 19,487 & 1 & 102 & 240 \\
    Ours (new!) & 45,588 & 6,205 & \bf 2,152 & \bf 710 \\
    \bottomrule
  \end{tabular}
  \caption{Aggregate comparison. We report number of instances solved optimally (Total); number solved only by that method (Unique); number of unsolved instances on which the method obtains the best valid lower bound (Best LB); the largest agent count solved in any instance (Max agents). }

  \label{tab:every-fifth-agent-comparison}
\end{table}

\begin{table}[htbp]
  \centering
  \small
  \begin{tabular}{lrrrr}
    \toprule
    Map family & BCP2 & CBSH2 & LCBS & Ours (new!) \\
    \midrule
    City & \bf 8,017 & 5,926 & 2,754 & 7,198 \\
    Empty & 4,380 & 3,980 & 2,307 & \bf 6,134 \\
    Game & \bf 14,031 & 7,984 & 4,981 & 8,285 \\
    Maze & \bf 1,612 & 1,172 & 952 & 1,259 \\
    Random & 5,682 & 4,702 & 3,540 & \bf 6,381 \\
    Room & \bf 1,386 & 1,245 & 1,113 & 1,297 \\
    Warehouse & 11,270 & 11,040 & 3,840 & \bf 15,034 \\
    \bottomrule
  \end{tabular}
  \caption{\#instances solved optimally in each map family.}
  \label{tab:radar-map-family-solved}
\end{table}
\section{Conclusion}

Rectangle, target, and corridor symmetry are combinatorial
challenges which impede optimal MAPF solving, especially with CBS. 
In this paper we consider how to reason about such
pathologies with reusable symbolic constraints rather
than detecting and treating them using localised
branching strategies~\cite{li2019rectangle}.
Our new Lazy-CBS-RTC solver treats rectangle symmetry using barrier disjunctions, target symmetry using cost-guarded persistent barriers, and corridor symmetry using ordering selectors with exit-time thresholds.
We show this approach is highly competitive with best-known optimal MAPF algorithms, often solving more problems, with more agents and dominating on important benchmarks such as \texttt{warehouse}. Future work
includes new formulations for treating {\em generalised} rectangle symmetries~\cite{li2021pairwise} 
and improving performance on large maps (such as \texttt{game}) by eliminating temporal symmetries~\cite{phillips2011sipp}.

\bibliography{references}
\end{document}